\documentclass[11pt]{article}

\usepackage[final]{acl}
\usepackage{booktabs}
\usepackage{graphicx}
\usepackage{times}
\usepackage{latexsym}
\usepackage{tabularx}
\usepackage[T1]{fontenc}
\usepackage{CJKutf8}
\usepackage{textcomp}
\newcommand{\patientpromptzh}[1]{\begin{CJK*}{UTF8}{gbsn}#1\end{CJK*}}
\newenvironment{patientprompt}{%
  \begin{quote}\small\raggedright
  \setlength{\parindent}{0pt}\setlength{\parskip}{0.4em}%
}{\end{quote}}

\usepackage[utf8]{inputenc}

\usepackage{microtype}

\usepackage{booktabs}

\usepackage{graphicx}

\title{Less Is More: Grounding Patient Simulators in Real Conversations}

\author{Elliot Schumacher \\
  Curai Health \\
  \texttt{elliot@curai.com} \\\And
  Abhishek Sharma \\
 Curai Health \\
  \texttt{abhishek.sharma@curai.com} \\}

\begin{document}
\maketitle
\begin{abstract}

Patient simulation supports scalable, controlled evaluation of medical chatbot accuracy and safety without requiring real patients to interact with experimental systems. However, clinical plausibility alone is insufficient: unrealistic information disclosure can change interview difficulty and distort assessments of chatbot performance.
We systematically compare prompted and fine-tuned open-weight simulators conditioned on the same case vignettes, using real patient--AI conversations to assess behavioral fidelity and consequences for chatbot evaluation.
We assess fidelity through clinical findings disclosed per message, diagnostic convergence relative to real conversations, vignette consistency, and discriminator-based measures of response distinguishability. Refining prompts against real patient disclosure and response-length measurements reduces the excessive disclosure produced by basic prompts, while fine-tuned models most closely match patient disclosure patterns. A prompt-only comparison on Chinese pediatric consultations further demonstrates the value of adapting instructions to the target population. In downstream testing, improved and fine-tuned simulators elicit longer interviews and expose substantially more evaluator-identified doctor errors per interview than basic simulators. These results show that behavioral fidelity matters for chatbot evaluation and support calibrating patient simulators to the populations they are intended to represent.

\end{abstract}

\section{Introduction}

Recent advances in conversational AI have enabled diagnostic systems
that gather information through dialogue before proposing a diagnosis
or clinical action \cite{tu2025amie,johri2025craftmd}. To evaluate these chatbots before real world deployment, many
frameworks use large language models as simulated patients
\cite{johri2025craftmd,schmidgall2024agentclinic}. However, how faithfully these simulators reproduce the behavior of
real patients and whether their deviations affect the interpretation
of evaluations remain open questions. Evidence from a randomized study using
medical scenarios shows that simulated interactions can fail to predict
difficulties observed with human participants \cite{bean2026reliability}.
Beyond general challenges in user simulation, including behavioral
realism and the validity of simulator-based evaluation
\cite{schatzmann2006survey,zhu2026realusersim}, clinical simulation
requires appropriate patient knowledge, realistic information
disclosure, and consistency with a plausible clinical presentation.
Recent work on persona-driven patient simulation has begun
to address variation in patient characteristics
\cite{kyung2025patientsim,schlager2026patients}, but does not
benchmark fidelity against conversations between real
patients and AI agents.

\begin{figure*}[t]
  \centering
  \includegraphics[width=\textwidth]{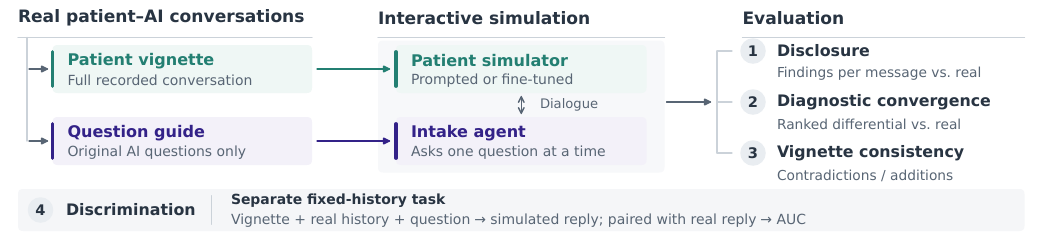}
  \caption{Simulation and evaluation workflow. Real conversations
supply vignettes for patient models and question guides for the
intake agent. Interactive simulations are evaluated for disclosure,
diagnostic convergence, and vignette consistency. Discrimination
separately compares real and simulated replies to the same
question after the same recorded history.}
  \label{fig:patient-simulator-methods}
\end{figure*}

Our goal is to determine how prompting and fine-tuning affect simulator fidelity to real patients, and whether those differences matter when evaluating an intake agent.
We focus on three dimensions of patient simulation.
First, we measure diagnostic convergence because the timing
of diagnostically relevant disclosures can change the
difficulty of an interview. Second, we measure disclosure
patterns because simulators should match the amount and type
of information real patients provide, including explicit
uncertainty. Third, we measure vignette consistency because
responses should preserve supplied case facts while allowing
plausible, compatible additions.

Prior studies have used patient actors~\cite{tu2025amie}
or recorded conversations between real patients and human
clinicians~\cite{schlager2026patients}. We evaluate these dimensions against a large set of real patient–AI intake conversations and test whether simulator choice changes chatbot errors uncovered during intake evaluation. We compare prompted open-weight models with fine-tuned open-weight models, supplying each simulator with the same vignette derived from a real patient--AI conversation.
Basic prompts disclose more information per response than real patients, both in our internal data and an open dataset. Improved prompts reduce this excess disclosure but still express uncertainty more frequently than real patients.
We fine-tune patient simulator models and find that they most closely match patient disclosure patterns.  Crucially, improved prompts and fine-tuned simulators expose more evaluator-identified doctor errors per interview, alongside longer conversations, showing how simulator choice affects downstream chatbot evaluation.

\begin{figure*}[t]
\centering
\includegraphics[width=\textwidth]{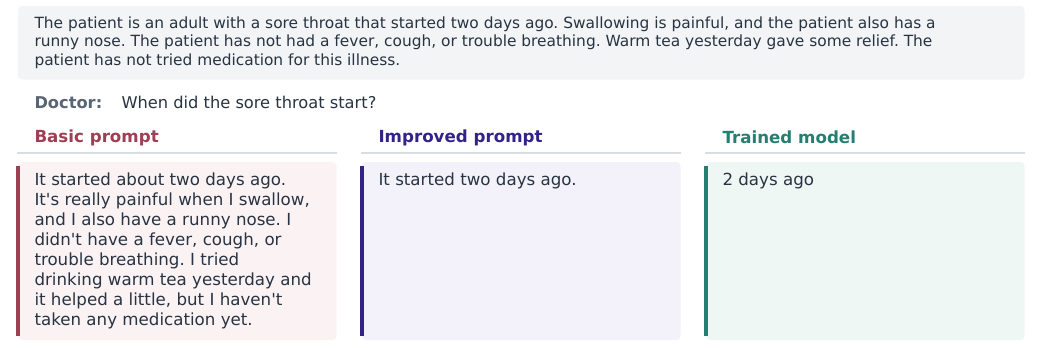}
\caption{Verbatim responses from Qwen3.5-9B simulators given the same fictional vignette and question. The basic prompt volunteers additional symptoms, denials, and treatment details; the improved prompt and trained model answer only the onset question, with different writing styles.}
\label{fig:sampled-patient-example}
\end{figure*}

\section{Data}

We studied completed diagnostic intakes from our virtual health platform, where patients describe their concern and answer AI questions before the visit is handed to a medical provider.  We sampled production conversations from 2026 that received an
AI-proposed intake diagnosis. We normalized the first-listed
diagnosis in the final intake output using \texttt{gpt-5.6-luna}. We retained at most ten conversations per normalized diagnosis to ensure diagnostic diversity.  We applied OpenAI's privacy filter \cite{openai2026privacyfilter}
to de-identify the conversations. The study cohort comprised 4,760 conversations, 2,241 normalized diagnosis concepts, and 127,356 patient messages, including messages after the intake diagnosis. We used 2,507 conversations for training, 1,253 for validation, and two separate 500-conversation test cohorts for the main simulator comparison and downstream evaluation. Training and validation were split at the conversation level; the test cohorts were patient-disjoint from training, validation, and each other. Selected validation cases informed prompt development.

We generated patient vignettes using
\texttt{gpt-5.6-luna} with low reasoning effort. The extraction instructions required patient-reported symptoms, timing, relevant history, medications, exposures, explicit denials, and uncertainty to be preserved, including contradictions and later corrections. Each vignette statement required a supporting quotation from a patient message, and automated checks verified the cited speaker and quotation against the source. Supporting quotations were used for verification and excluded from downstream inputs. Vignette construction and supervised training used the full
conversations. For the disclosure evaluation, original conversations
were restricted to messages through the intake diagnosis.

\section{Chat Simulation}

We compare prompted and fine-tuned open-weight models to assess how closely each approach reproduces real patient behavior. In the main simulator comparison, the patient model generated the opening complaint and all subsequent replies.  Fig. \ref{fig:patient-simulator-methods} summarizes the simulation and evaluation workflow.

\subsection{Patient Simulators}

\paragraph{Prompted Models} At each step, the patient model received the vignette, its assigned instructions, and the simulated conversation so far, and generated a single patient message. Prompt refinement using OpenAI Codex targeted discrepancies between simulated
and real patient disclosure rates and response lengths on
validation cases. We selected each model's prompt by minimizing
the mean absolute log ratio between simulated and real values
across five equally weighted measures: positive, negative,
known-value, and unknown assertions per response, and words
per response. Prompts and the selection criterion were fixed
before test evaluation. 

We compared four instruction sets: (i) basic role-play instructions adapted from the AMIE patient-agent prompt~\cite{tu2025amie}, asking the model to answer truthfully as the described patient; (ii) \textit{Behavioral guidance}, adding writing-style and disclosure instructions to the basic prompt; (iii) \textit{Factual guidance}, emphasizing concise answers to the current question and uncertainty when the profile does not support an answer; and (iv) \textit{Factual + disclosure}, adding the same disclosure guidance to the factual-guidance prompt.

The disclosure guidance favors a brief opening complaint, direct answers, and explicit negatives when requested or relevant to the presenting concern, while discouraging unrelated denials and unsolicited symptom checklists. The behavioral guidance condition used aggregate statistics from the training split. Each case was assigned a terse, brief, or detailed writing
tendency, with assignment probabilities estimated from the
training conversations. Assignments were fixed across
experimental conditions and reruns.  These preferences were soft instructions rather than word limits. No original patient response examples were supplied to the simulator. All conditions used the same vignette.

We compared
\texttt{Qwen3.5-9B}~\cite{qwen2026qwen35} and
\texttt{Gemma 4 31B}~\cite{gemmateam2026gemma4},
with reasoning disabled. We evaluated four prompts on validation data and then report results for the basic prompt
and the best prompt improved for each model in the test cohort. Additional validation comparisons with \texttt{gpt-5.6-luna} and Nemotron 4B showed similar patterns (Appendix).

\paragraph{Trained Models}
We fine-tuned \texttt{Qwen3.5-9B} and \texttt{Gemma~4~31B}  on 67,284 patient responses from the 2,507 training conversations. Each example paired the vignette, preceding production dialogue, and basic AMIE-derived prompt with the next recorded patient response. Loss was averaged over supervised response tokens, including end-of-turn tokens; prompt and history tokens were masked. Training ran for one epoch with a learning rate of $10^{-5}$, an effective batch size of 32, and a maximum sequence length of 8,192 tokens. We shortlisted the two checkpoints with the lowest token-averaged
loss on a fixed subset of 5,000 validation responses, then selected
the final checkpoint by token-averaged loss across all 34,098
validation responses. Decoding settings were identical for prompted and fine-tuned
Gemma but differed for Qwen; full settings are provided in
Appendix~\ref{app:decoding}.

\subsection{Intake Agent}
To keep simulated interviews comparable to their real counterparts, the intake agent received an ordered guide derived from the original AI-agent questions, along with the simulated conversation history. It had no access to the vignette or original patient responses.  We used \texttt{gpt-5.6-luna} with low reasoning effort as the intake agent.

The agent asked one question at a time, following the guide’s style while adapting to the patient’s answers, skipping irrelevant or already answered questions, and adding follow-up questions when needed. A separate call to the same model checked that each question
requested a single piece of information, with violations returned
for revision. The agent was instructed to finish when it could provide a reasonable provisional diagnosis and further questioning was unlikely to materially change its assessment, returning up to three ranked diagnoses. Conversations were capped at 40 doctor messages.  The agent was explicitly told not to refer the patient to an emergency or urgent care setting, since the original AI agent did not recommend this in the underlying production cases.

\section{Metrics}

\subsection{Disclosure Metrics}
We observed differences between real and simulated patients in
expressions of uncertainty and unsolicited negative findings.
To quantify these differences, we measured clinical information
disclosure at the message level.  We used \texttt{gpt-5.6-luna} with low reasoning effort to extract patient-reported clinical assertions from real and simulated intake conversations. Each assertion was supported by a patient quotation and classified as positive (explicit presence or occurrence), negative (explicit absence or denial), known value (a stated measurement or descriptive attribute, such as duration), or unknown (explicit uncertainty about a specific clinical attribute). Missing or unasked information was not classified as unknown. Doctor questions contextualized answers (e.g., ``yes'' to a fever question indicates fever) but supplied no patient facts; the extractor did not receive the vignette. 

For each category, we pooled counts across conversations and
reported assertions per 100 patient messages, including opening
messages and messages without extracted assertions in the
denominator. We also calculated each category's proportion of
all extracted assertions. Repeated assertions about the same attribute counted once within each response and separately in subsequent responses. Assertions were evaluated at each response, preserving earlier uncertainty even when the patient later confirmed or corrected the information.

\subsection{Diagnostic Convergence}
Disclosure counts do not capture diagnostic relevance. A simulator can make intake artificially easy by volunteering decisive findings early, even when its disclosure counts resemble those of real patients. 
At answered turn $t$, we define the diagnostic convergence gap as
\[
\Delta_{t} =100\left[ \mathrm{RBO}(D^{\mathrm{sim}}_{t},D^{\mathrm{ref}}) - \mathrm{RBO}(D^{\mathrm{real}}_{t},D^{\mathrm{ref}}) \right]
\]
where $D^{\mathrm{sim}}_t$ and $D^{\mathrm{real}}_t$ are ranked
differentials inferred from the simulated and real conversations
through turn $t$, and $D^{\mathrm{ref}}$ is the reference
differential derived from the full case. Rank-biased overlap
(RBO) measures similarity between ranked lists, giving greater
weight to higher-ranked matches~\cite{webber2010rbo}.
RBO has a hyperparameter $p$ that controls the emphasis on leading ranks. For our finite-list calculation, as $p$ approaches 1, the score approaches full-list overlap regardless of ordering, whereas $p=0.5$ assigns approximately 99\% of the weight to the top five ranks. We used $p=0.75$ to emphasize agreement among leading diagnoses while retaining contributions from lower ranks.

We used GPT-6 Luna without reasoning to generate each differential in two steps: proposing 20 candidate diagnoses, then ranking the 10 most likely.
Before computing RBO, we aligned diagnosis names referring to the
same underlying condition, including synonyms and differences in
specificity that preserved the core diagnosis.

We evaluated 500 patient-disjoint test cases at answered turns 1, 2, 3, 5, 8, 10, and 15. At each turn, we compared differentials inferred from the cumulative simulated and real conversations up to that turn using $\Delta_t$, with 95\% confidence intervals from 10,000 conversation-level bootstrap resamples. Positive $\Delta_{t}$ values mean that the simulated differential is closer to the reference at that turn, indicating that the simulated patient may already have disclosed more information relevant to the differential. Each comparison includes cases whose real conversation reaches that turn; simulations that ended earlier retain their final transcript. 
\begin{figure*}[t]
  \centering
  \includegraphics[width=\textwidth]{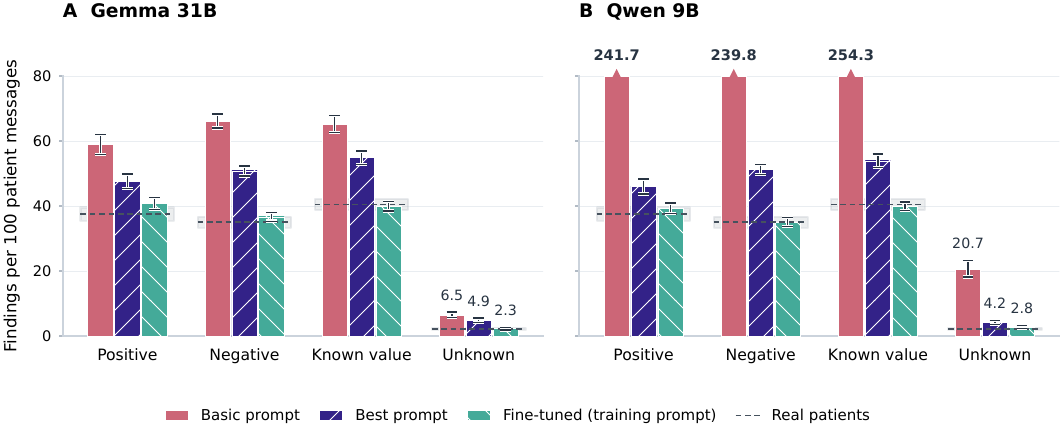}
  \caption{Clinical disclosure per 100 patient messages on 500 patient-disjoint test cases. Error bars and shaded bands show 95\% paired-bootstrap CIs; dashed lines denote real patients. Best prompts were chosen on validation: \textit{Behavioral guidance} (Gemma) and \textit{Factual + disclosure} (Qwen).}
  \label{fig:patient-simulator-test-disclosure}
\end{figure*}

\subsection{Vignette Consistency}
Patient simulators should remain faithful to supplied case facts while allowing plausible details that the vignette does not explicitly specify. We therefore evaluate consistency under an open-world interpretation: unmentioned findings are not assumed absent, and missing information does not imply that the patient would be uncertain about it. We distinguish compatible additions from contradictions without treating those additions as verified patient facts, and assess whether expressions of uncertainty conflict with the patient's documented knowledge.

We used \texttt{gpt-5.6-luna} with low reasoning effort to classify each extracted assertion as \textit{supported by the vignette}, a \textit{compatible addition}, a \textit{contradiction}, or \textit{indeterminate}. Supported assertions were explicitly stated.
A contradiction is an assertion that clearly does not align with the vignette.
Compatible additions were unstated details that plausibly coexisted with the vignette. For unknown assertions, the evaluator assessed consistency with the patient’s stated knowledge, separating compatible uncertainty from compatible clinical additions. Each assertion was evaluated at the turn where it occurred, so later corrections did not erase earlier contradictions. We reported contradictions and compatible additions as pooled counts per 100 patient messages, including opening messages and messages without extracted assertions in the denominator.

\subsection{Real-vs-Simulated Discrimination}
Matching aggregate disclosure metrics does not guarantee realistic response content or style. We therefore trained two discriminators per simulator: one embedding-based and one feature-based. We used 500 training, 300 validation, and 500 test conversations, pairing real and simulated answers at answered turns 1, 3, 5, 7, and 10. Each simulated answer was generated from a \textit{GPT-6-Sol}-generated vignette, the real preceding history, and the current question. Simulated replies never entered subsequent history, keeping the question and preceding dialogue identical within each pair.

The embedding-based discriminator provides a benchmark for
how separable real and simulated responses are: each response, together with
its preceding history, is embedded with OpenAI
\texttt{text-embedding-3-large}, and a logistic regression on the
difference between the real and simulated embeddings predicts which response
is real. The second uses 10 interpretable features capturing response
length, writing style, and lexical overlap with the clinician
question (Appendix~\ref{app:discriminator-details}). Feature differences
were standardized and passed to the same logistic regression. Both
discriminators were fit on the training split, with regularization selected
on validation. We report AUC for identifying the real response in each pair. AUC values closer to 0.5 indicate less distinguishability
under the evaluated classifier, with 0.5 corresponding to
chance-level discrimination.

\section{Results}

\begin{figure*}[t]
  \centering
  \includegraphics[width=\textwidth]{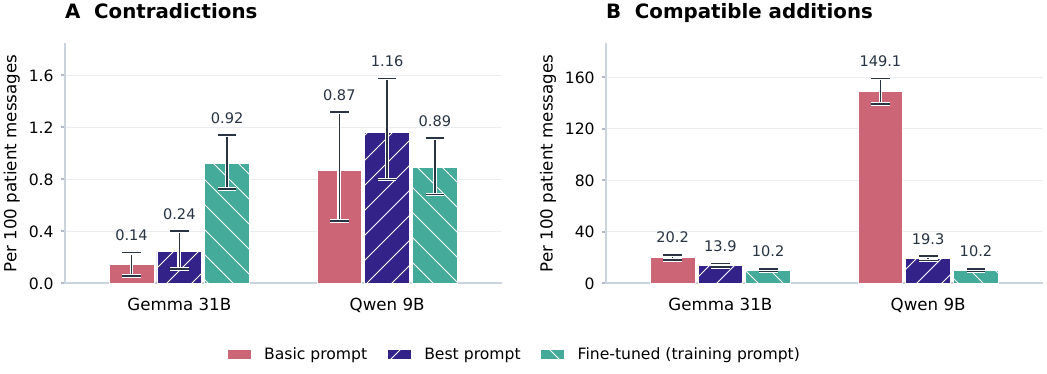}
  \caption{Vignette contradictions and compatible additions per 100 patient messages on 500 patient-disjoint test cases (95\% paired-bootstrap CIs). Compatible additions are plausible unstated details or uncertainty, not verified facts. Panels use different scales; original-chat grounding is omitted because vignettes derive from those chats.}
  \label{fig:patient-simulator-test-grounding}
\end{figure*}

\begin{figure*}[t]
  \centering
  \includegraphics[width=\textwidth]{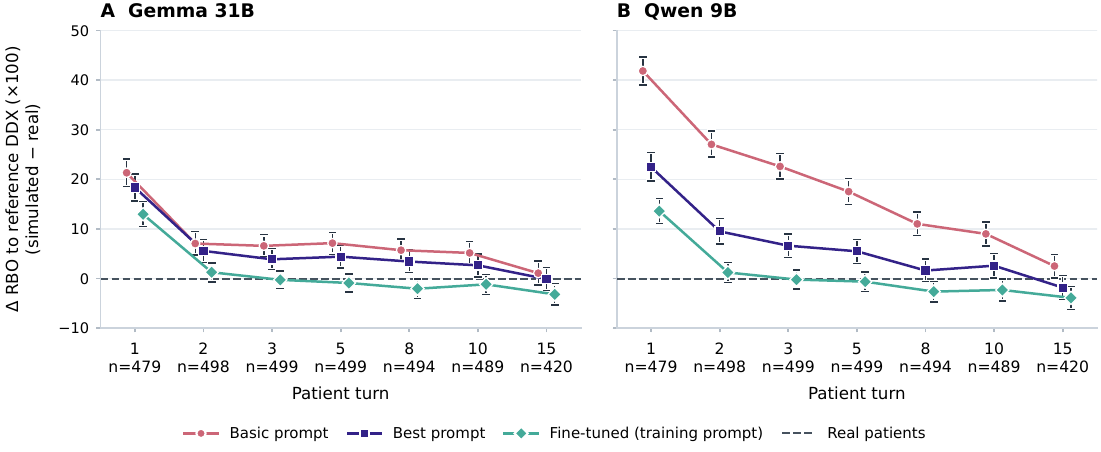}
  \caption{Diagnostic convergence gap on 500 patient-disjoint test
cases. Positive values indicate that simulated conversations are
closer to the full-case reference differential than real conversations
at the same turn. The dashed line marks zero gap; error bars show
95\% paired-bootstrap confidence intervals.}
  \label{fig:patient-simulator-test-ddx-gap}
\end{figure*}

\begin{figure}[t]
  \centering
  \includegraphics[width=0.48\textwidth]{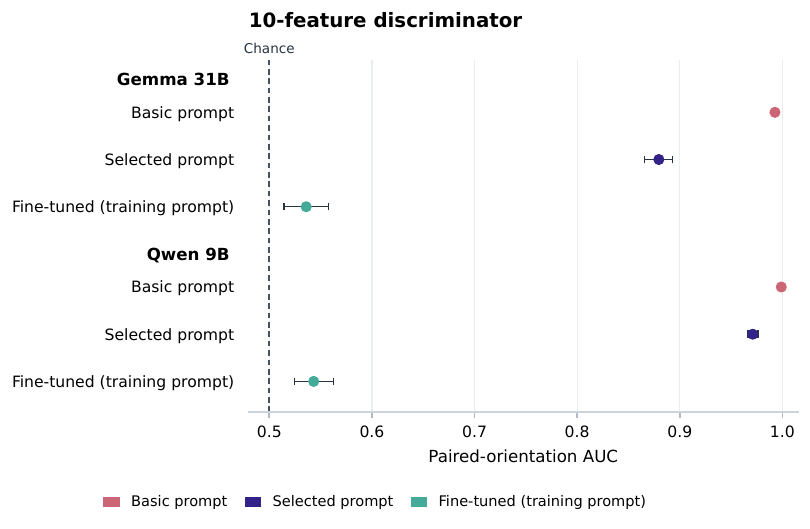}
  \caption{Real-vs-simulated discrimination using the 10-feature logistic regression on 500 conversations (2,490 turns) per simulator. 
  Both fine-tuned simulators are harder to distinguish from real patient responses, leading to a lower paired-orientation AUC (the dashed line at 0.5 marks random chance).
  }
  \label{fig:discriminator-features}
\end{figure}

\paragraph{Basic Prompts Overshare, Tuned Prompts Can Help} 
Basic prompts overdisclosed all four assertion types per patient message, with larger deviations for Qwen than Gemma; Figure~\ref{fig:sampled-patient-example} illustrates this behavior.  Basic prompts also showed larger diagnostic convergence gaps, especially for Qwen (Figure~\ref{fig:patient-simulator-test-ddx-gap}), indicating that simulated conversations approached the reference differential earlier than real conversations. The large early convergence gap is consistent with simulators front-loading information from the full-case vignette that real patients disclose more gradually. Improved prompts reduced these gaps, particularly for Qwen.

Despite these improvements, prompted simulators continued to disclose more information than real patients, particularly early in the interview. Similar patterns occur in compatible additions, although some differences are not significant. Contradictions show a different pattern despite remaining quite low overall (Fig \ref{fig:patient-simulator-test-grounding}).  Contradiction point estimates rose from 0.14 to 0.24 per 100 messages
for Gemma and from 0.87 to 1.16 for Qwen when moving from the basic
to the selected prompt. Finally, both basic and selected-prompt responses remained distinguishable from real patient responses (Figure~\ref{fig:discriminator-features}), indicating persistent differences in their content or communication style.

\paragraph{Trained Models Better Match Patient Disclosure} For both Qwen and Gemma, fine-tuning brought positive, negative, known-value, and unknown disclosure rates closer to those of real patients (Fig. \ref{fig:patient-simulator-test-disclosure}).  Fine-tuning also narrowed the diagnostic convergence gap, although it remained large and statistically significant at the first turn.  Our discriminator distinguished fine-tuned responses from real patient responses less readily than prompted ones, with paired-orientation AUCs closer to chance.

Fine-tuned Gemma produced significantly more contradictions than its prompted counterparts, although the absolute rate remained low at 0.92 per 100 patient messages.  For fine-tuned Gemma, denials that conflicted with vignette facts
accounted for 33 of 85 contradictory assertions (38.8\%). The fine-tuned models had similar contradiction rates (0.89 for Qwen versus 0.92 for Gemma per 100 messages).
Fine-tuned models also produced fewer compatible additions
than either prompted condition. This may reflect their more
concise replies, which leave fewer opportunities to elaborate
beyond the supplied facts.

\paragraph{Do patient simulators matter downstream?}We tested whether improved and fine-tuned simulators uncover more doctor errors per interview than basic simulators.
We compared Qwen3.5-9B patient simulators using the basic prompt, improved prompt, or fine-tuning on 500 cases from a separate test cohort. We used a fixed Qwen3.5-9B doctor with an adaptive intake prompt that requested one question at a time, continuing until the doctor declared intake complete or reached a cap of 40 exchanges. Each interview began with the original patient opening, followed
by a standardized chief-concern question answered by the simulator. An LLM evaluator reviewed the full simulated conversation and assessed each follow-up question, identifying four types of doctor error: requesting information already adequately answered, repeating a question after an explicit unknown without useful re-framing, asking a question with no reasonable complaint-specific benefit, and asking a materially unclear or unanswerable question. Unresolved judgments were adjudicated using only the target question and preceding dialogue.

\begin{table}[t]
\centering
\small
\setlength{\tabcolsep}{3pt}
\begin{tabular}{lrrr}
\toprule
Simulator &
\shortstack{Exchanges\\per chat} &
\shortstack{Errors/chat\\(95\% CI)} &
\shortstack{Errors per\\100 follow-ups} \\
\midrule
Basic    & 4.06  & 0.42 [0.30, 0.55] & 13.6 \\
Improved & 9.77  & 1.69 [1.25, 2.17] & 19.3 \\
Trained  & 14.32 & 1.58 [1.20, 1.99] & 11.9 \\
\bottomrule
\end{tabular}
\caption{LLM-assessed doctor errors under a fixed adaptive intake
policy across 500 test cases per simulator. Metrics use completed
interviews ($n=491/496/484$ for basic/improved/trained).
Brackets give 95\% percentile confidence intervals from 10,000 paired
case-bootstrap resamples. Error rates exclude the fixed opening
exchange; interview length includes it.}
\label{tab:downstream-doctor-errors}
\end{table}

\begin{figure}[t]
  \centering
  \includegraphics[width=\columnwidth]{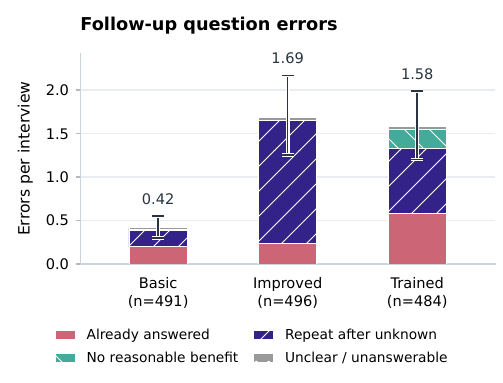}
  \caption{LLM-identified chatbot errors by category on the separate 500-case test cohort. Stacked bars show errors per interview; the fixed opening is excluded from counts. Error bars show 95\% paired-bootstrap CIs for the totals; segments are point estimates.}
  \label{fig:downstream-error-breakdown}
\end{figure}

The improved and trained simulators exposed more LLM-identified errors per completed chat than the basic prompt (1.69 and 1.58 versus 0.42), alongside longer interviews (9.77 and 14.32 versus 4.06 exchanges, see Table \ref{tab:downstream-doctor-errors}).  Less informative replies can require more follow-up questioning, exposing errors that basic simulators may bypass by volunteering information before it is requested.  Errors per question did not differ significantly between the trained and basic simulators. 

The error breakdown (Figure~\ref{fig:downstream-error-breakdown})
shows that reasking after explicit uncertainty accounted for
84.1\% of identified errors with the improved prompt. The trained
simulator exposed a broader mix, including requests for
already-answered information (36.4\%) and questions with no
reasonable complaint-specific benefit (13.8\%). See Appendix Table \ref{tab:downstream-doctor-errors-appendix} for further results.  We leave post-training against these error objectives as future work.

\subsection{How do other patient populations compare?}

\begin{table}[t]
\centering
\footnotesize
\newcommand{\imcsCI}[3]{\shortstack{#1\\[-1pt]{\scriptsize[#2,\,#3]}}}
\setlength{\tabcolsep}{2pt}
\renewcommand{\arraystretch}{1.1}
\begin{tabular*}{\columnwidth}{@{\extracolsep{\fill}}lcccc@{}}
\toprule
Setting & Pos. & Neg. & Known & Unk. \\
\midrule
Our patients & \imcsCI{37.5}{35.6}{39.6} & \imcsCI{35.1}{33.4}{36.8} & \imcsCI{40.5}{38.8}{42.3} & \imcsCI{2.3}{1.9}{2.6} \\
\midrule
IMCS real & \imcsCI{63.5}{59.1}{68.2} & \imcsCI{23.3}{20.8}{25.8} & \imcsCI{66.7}{62.3}{71.2} & \imcsCI{2.4}{1.6}{3.2} \\
\midrule
Basic & \imcsCI{170.8}{159.1}{182.5} & \imcsCI{100.5}{93.4}{108.2} & \imcsCI{238.8}{226.6}{251.6} & \imcsCI{19.6}{16.1}{23.0} \\
Prev. Best & \imcsCI{113.5}{107.4}{120.6} & \imcsCI{56.1}{52.2}{60.0} & \imcsCI{154.4}{147.3}{162.0} & \imcsCI{8.2}{6.5}{10.4} \\
Adapted & \imcsCI{65.1}{60.8}{69.7} & \imcsCI{49.1}{45.6}{52.7} & \imcsCI{98.6}{92.8}{104.6} & \imcsCI{8.9}{7.3}{10.5} \\
\bottomrule
\end{tabular*}
\par\vspace{3pt}
\begin{tabular*}{\columnwidth}{@{\extracolsep{\fill}}lrrrrr@{}}
Mean & Ours & IMCS & Basic & Prev. & Adapted \\
\midrule
Chars/msg & \textemdash & 13.7 & 113.5 & 38.8 & 21.6 \\
Patient turns/chat & 25.54 & 9.07 & 6.49 & 8.06 & 8.68 \\
\bottomrule
\end{tabular*}
\caption{Qwen3.5-9B on 200 held-out IMCS-21 cases; our patients (n=500) for context. Disclosure rates are findings per 100 patient messages, with pointwise 95\% case-bootstrap CIs. Adapted denotes IMCS-adapted. }
\label{tab:imcs-test-prompt-ablation}
\end{table}

Patient communication may vary across populations and care settings.  To explore this, we evaluated 200 cases from the official test split of IMCS-21, a dataset of Chinese online pediatric consultations~\cite{chen2022imcs21}. Using Qwen3.5-9B~\cite{qwen2026qwen35}, we compared basic patient-role instructions, our improved prompt, and an IMCS-adapted prompt developed using development cases and emphasizing concise, question-specific replies and selective disclosure. Task instructions were primarily in English, while clinical inputs and simulated dialogue were in Chinese. We use the same simulation approach otherwise.

We compared simulations with their paired original IMCS consultations using positive, negative, known-value, and explicit-unknown findings, mean characters per message, and patient turns per chat. We included the 500 test conversations from our platform
as a contextual reference
(Table~\ref{tab:imcs-test-prompt-ablation}). Compared with our patients, IMCS patients disclosed more positive and known-value findings per message, fewer negative findings, and a similar rate of explicit unknowns.

Across both datasets, basic simulators disclose more findings
per message than real patients.  Our improved prompt reduces disclosure rates but remains overly informative.  The IMCS-adapted prompt brought positive, negative, and known-value
disclosure rates closest to the real consultations, nearly matching
positive disclosures, although negative and known-value rates
remained elevated.  Explicit uncertainty remained elevated relative to real IMCS chats under all three prompts. 

\section{Related Work}

Patient simulators support diagnostic-agent training in AMIE~\cite{tu2025amie} and interactive evaluation in CRAFT-MD and AgentClinic~\cite{johri2025craftmd,schmidgall2024agentclinic}. These studies primarily assess clinical agents; our focus is the behavioral fidelity of the simulated patients used to train or evaluate them.

PatientSim~\cite{kyung2025patientsim} grounds simulated patients in real clinical records and evaluates factual accuracy and persona consistency. We study whether simulated patients reproduce the disclosure patterns observed in actual patient--AI conversations. 
Patients With Personality~\cite{schlager2026patients} and
EasyMED~\cite{zhang-etal-2026-human} evaluate simulators against real patient--physician encounters and human standardized patients, respectively. Our reference data instead capture actual patients communicating with an AI intake agent. This distinction matters because disclosure, elaboration, and expressions of uncertainty may depend on whom patients are addressing.

Matos et al.~\cite{matos2026complexities} study patient--AI
communication and triage, but most conversations ended before
completion: only 289 of 2,053 (14\%) reached a completed triage
recommendation. We use a larger completed-intake cohort to compare
prompting and fine-tuning and measure the interview errors
different simulators expose. Eeyore~\cite{liu2025eeyore} uses supervised and preference-based
training for depression simulation. DIAL~\cite{zhu2026dial}
uses adversarial training and evaluates whether simulations reproduce
real downstream failure patterns in mental health support. PSI-Bench~\cite{hoang2026psibench} and
\citet{hoang-etal-2026-llms} assess simulator fidelity
against human chat in depression and motivational
interviewing, respectively. Earlier work evaluated user simulators against recorded human--computer dialogue~\cite{schatzmann2005quantitative} and developed medical simulators with positive, negative, and uncertain symptom responses~\cite{liu2018diagnosis}.

\section{Conclusion}

Benchmarking against real patient data shows that medically plausible information alone is insufficient: simulators must also match how patients communicate and disclose information.  Basic prompts overshare information compared to real patients.  Improved prompting and fine-tuning narrow this gap, although
closer behavioral matching does not consistently improve
vignette consistency.  Simulator choice also affects downstream evaluation: improved
and fine-tuned simulators expose more LLM-identified doctor errors per interview than simulators using basic prompts. Future work should benchmark simulators against observed communication
in the target population and care setting.

\section*{Limitations}

Our primary dataset consists of completed diagnostic intakes from
one virtual health platform. Although we also evaluate Chinese
pediatric consultations, our findings may not generalize to other
specialties, languages, cultural contexts, or care settings.
Capping conversations per diagnosis also means that our cohort
does not reflect the platform's natural disease frequencies.

Our evaluations rely on LLM judgments, which may contain systematic
errors or favor particular response styles. We refined the evaluation
prompts using validation data, but automated checks do not replace
independent human assessment. The Chinese-language evaluation was
also automated, without adjudication by Chinese-speaking reviewers.

Vignettes are imperfect representations of patients. They may omit
relevant details and cannot fully capture patients' knowledge,
memory, or access to information about their health. Consequently,
vignette consistency does not establish that an unstated but
compatible assertion is true of the original patient.

Privacy restrictions prevent public release of the internal
conversations, limiting independent replication on the same data. This study was conducted as a quality-improvement activity. Conversations underwent
de-identification before experimentation and will not be
publicly released to protect patient privacy.

\bibliography{custom}

@article{tu2025amie,
  title = {Towards conversational diagnostic artificial intelligence},
  author = {Tu, Tao and Schaekermann, Mike and Palepu, Anil and
            Saab, Khaled and Freyberg, Jan and Tanno, Ryutaro and
            Wang, Amy and Li, Brenna and Amin, Mohamed and Cheng, Yong and
            Vedadi, Elahe and Tomasev, Nenad and Azizi, Shekoofeh and
            Singhal, Karan and Hou, Le and Webson, Albert and
            Kulkarni, Kavita and Mahdavi, S. Sara and Semturs, Christopher and
            Gottweis, Juraj and Barral, Joelle and Chou, Katherine and
            Corrado, Greg S. and Matias, Yossi and Karthikesalingam, Alan and
            Natarajan, Vivek},
  journal = {Nature},
  year = {2025},
  volume = {642},
  number = {8067},
  pages = {442--450},
  doi = {10.1038/s41586-025-08866-7},
  url = {https://www.nature.com/articles/s41586-025-08866-7}
}

@misc{gemmateam2026gemma4,
  title         = {{Gemma 4} Technical Report},
  author        = {{Gemma Team}},
  year          = {2026},
  eprint        = {2607.02770},
  archivePrefix = {arXiv},
  primaryClass  = {cs.CL},
  url           = {https://arxiv.org/abs/2607.02770}
}

@inproceedings{zhang-etal-2026-human,
  title     = {Human or {LLM} as Standardized Patients?
               A Comparative Study in Medical Education},
  author    = {Zhang, Bingquan and
               Liu, Xiaoxiao and
               Wang, Yuchi and
               Lei, Zhou and
               Xie, Qianqian and
               Wang, Benyou},
  booktitle = {Proceedings of the 64th Annual Meeting of the
               Association for Computational Linguistics
               (Volume 1: Long Papers)},
  year      = {2026},
  publisher = {Association for Computational Linguistics},
  pages     = {26988--27012},
  doi       = {10.18653/v1/2026.acl-long.1243},
  url       = {https://aclanthology.org/2026.acl-long.1243/}
}

@inproceedings{hoang-etal-2026-llms,
  title     = {{LLM}s as Standardised Patients for Motivational
               Interviewing: How Faithful Are They?},
  author    = {Hoang, Van and Rogers, Eoin and Ross, Robert},
  booktitle = {Proceedings of the 11th Workshop on Computational
               Linguistics and Clinical Psychology ({CLPsych} 2026)},
  year      = {2026},
  publisher = {Association for Computational Linguistics},
  pages     = {258--270},
  doi       = {10.18653/v1/2026.clpsych-1.21},
  url       = {https://aclanthology.org/2026.clpsych-1.21/}
}

@article{johri2025craftmd,
  title = {An evaluation framework for clinical use of large language
           models in patient interaction tasks},
  author = {Johri, Shreya and Jeong, Jaehwan and Tran, Benjamin A. and
            Schlessinger, Daniel I. and Wongvibulsin, Shannon and
            Barnes, Leandra A. and Zhou, Hong-Yu and Cai, Zhuo Ran and
            Van Allen, Eliezer M. and Kim, David and Daneshjou, Roxana and
            Rajpurkar, Pranav},
  journal = {Nature Medicine},
  year = {2025},
  volume = {31},
  number = {1},
  pages = {77--86},
  doi = {10.1038/s41591-024-03328-5},
  url = {https://www.nature.com/articles/s41591-024-03328-5}
}

@article{chen2022imcs21,
  title   = {A benchmark for automatic medical consultation system:
             frameworks, tasks and datasets},
  author  = {Chen, Wei and Li, Zhiwei and Fang, Hongyi and
             Yao, Qianyuan and Zhong, Cheng and Hao, Jianye and
             Zhang, Qi and Huang, Xuanjing and Peng, Jiajie and
             Wei, Zhongyu},
  journal = {Bioinformatics},
  year    = {2023},
  volume  = {39},
  number  = {1},
  pages   = {btac817},
  doi     = {10.1093/bioinformatics/btac817},
  url     = {https://doi.org/10.1093/bioinformatics/btac817}
}

@misc{matos2026complexities,
  title = {The complexities of patient-centred conversational artificial intelligence},
  author = {Matos, Jo{\~a}o and Buege, Olivia and Cheung, Donny and
            Collins, Gary S. and Dhiman, Paula and Li, Nan and Mao, Bingyu and
            Nelson, Benjamin W. and Ouroutzoglou, Michail and
            Varghese, Paul and Amar, Jonathan},
  year = {2026},
  eprint = {2607.08625},
  archivePrefix = {arXiv},
  primaryClass = {cs.AI},
  doi = {10.48550/arXiv.2607.08625},
  url = {https://arxiv.org/abs/2607.08625}
}

@inproceedings{liu2025eeyore,
  title = {{Eeyore}: Realistic Depression Simulation via
           Expert-in-the-Loop Supervised and Preference Optimization},
  author = {Liu, Siyang and Brie, Bianca and Li, Wenda and
            Biester, Laura and Lee, Andrew and Pennebaker, James and
            Mihalcea, Rada},
  booktitle = {Findings of the Association for Computational Linguistics: ACL 2025},
  year = {2025},
  pages = {13750--13770},
  publisher = {Association for Computational Linguistics},
  doi = {10.18653/v1/2025.findings-acl.707},
  url = {https://aclanthology.org/2025.findings-acl.707/}
}

@inproceedings{zhu2026dial,
  title = {{DIAL}: Direct Iterative Adversarial Learning for
           Realistic Multi-Turn Dialogue Simulation},
  author = {Zhu, Ziyi and Tieleman, Olivier and Stamatis, Caitlin A. and
            Smyth, Luka and Hull, Thomas D. and Cahn, Daniel Reid and
            Chen, Jinghong and Malgaroli, Matteo},
  booktitle = {Findings of the Association for Computational Linguistics: EMNLP 2026},
  year = {2026},
  pages = {925--942},
  publisher = {Association for Computational Linguistics},
  doi = {10.18653/2026.findings-emnlp.46},
  url = {https://aclanthology.org/2026.findings-emnlp.46/}
}

@inproceedings{hoang2026psibench,
  title = {{PSI-Bench}: Interpretable and Clinically Meaningful
           Evaluation of Depression Patient Simulators},
  author = {Hoang, Nguyen Khoi and Mehri, Shuhaib and Hsu, Tse-An and
            Sun, Yi-Jyun and Truong, Quynh Xuan Nguyen and
            Doan, Khoa D and Hakkani-T{\"u}r, Dilek},
  booktitle = {Proceedings of the 1st Workshop on Multimodal,
               Multilingual, and Multicultural Mental Health
               and Psychotherapy (MultiPsyche)},
  year = {2026},
  pages = {118--144},
  publisher = {Association for Computational Linguistics},
  doi = {10.18653/2026.multipsyche-1.10},
  url = {https://aclanthology.org/2026.multipsyche-1.10/}
}

@inproceedings{schatzmann2005quantitative,
  title = {Quantitative Evaluation of User Simulation Techniques
           for Spoken Dialogue Systems},
  author = {Schatzmann, Jost and Georgila, Kallirroi and Young, Steve},
  booktitle = {Proceedings of the 6th SIGdial Workshop on Discourse and Dialogue},
  year = {2005},
  pages = {45--54},
  publisher = {Special Interest Group on Discourse and Dialogue (SIGdial)},
  doi = {10.18653/v1/2005.sigdial-1.6},
  url = {https://aclanthology.org/2005.sigdial-1.6/}
}

@inproceedings{liu2018diagnosis,
  title = {Task-oriented Dialogue System for Automatic Diagnosis},
  author = {Liu, Qianlong and Wei, Zhongyu and Peng, Baolin and
            Dai, Xiangying and Tou, Huaixiao and Chen, Ting and
            Huang, Xuanjing and Wong, Kam-fai},
  booktitle = {Proceedings of the 56th Annual Meeting of the
               Association for Computational Linguistics
               (Volume 2: Short Papers)},
  year = {2018},
  pages = {201--207},
  publisher = {Association for Computational Linguistics},
  doi = {10.18653/v1/P18-2033},
  url = {https://aclanthology.org/P18-2033/}
}

@misc{openai2026privacyfilter,
  author = {{OpenAI}},
  title  = {Introducing {OpenAI Privacy Filter}},
  year   = {2026},
  month  = apr,
  url    = {https://openai.com/index/introducing-openai-privacy-filter/},
  note   = {Accessed November 12, 2026}
}

@misc{qwen2026qwen35,
  title  = {{Qwen3.5}: Towards Native Multimodal Agents},
  author = {{Qwen Team}},
  year   = {2026},
  month  = feb,
  url    = {https://qwen.ai/blog?id=qwen3.5}
}

@misc{schmidgall2024agentclinic,
  title = {{AgentClinic}: a multimodal agent benchmark to evaluate {AI}
           in simulated clinical environments},
  author = {Schmidgall, Samuel and Ziaei, Rojin and Harris, Carl and
            Reis, Eduardo and Jopling, Jeffrey and Moor, Michael},
  year = {2024},
  eprint = {2405.07960},
  archivePrefix = {arXiv},
  primaryClass = {cs.HC},
  doi = {10.48550/arXiv.2405.07960},
  url = {https://arxiv.org/abs/2405.07960},
  note = {arXiv preprint}
}

@article{bean2026reliability,
  title = {Reliability of {LLMs} as medical assistants for the general
           public: a randomized preregistered study},
  author = {Bean, Andrew M. and Payne, Rebecca Elizabeth and Parsons, Guy and
            Kirk, Hannah Rose and Ciro, Juan and Mosquera-G{\'o}mez, Rafael and
            Hincapi{\'e} M, Sara and Ekanayaka, Aruna S. and
            Tarassenko, Lionel and Rocher, Luc and Mahdi, Adam},
  journal = {Nature Medicine},
  year = {2026},
  volume = {32},
  number = {2},
  pages = {609--615},
  doi = {10.1038/s41591-025-04074-y},
  url = {https://www.nature.com/articles/s41591-025-04074-y}
}

@article{schatzmann2006survey,
  title = {A survey of statistical user simulation techniques for
           reinforcement-learning of dialogue management strategies},
  author = {Schatzmann, Jost and Weilhammer, Karl and Stuttle, Matt and
            Young, Steve},
  journal = {The Knowledge Engineering Review},
  year = {2006},
  volume = {21},
  number = {2},
  pages = {97--126},
  doi = {10.1017/S0269888906000944},
  url = {https://doi.org/10.1017/S0269888906000944}
}

@misc{zhu2026realusersim,
  title = {{RealUserSim}: Bridging the Reality Gap in Agent Benchmarking
           via Grounded User Simulation},
  author = {Zhu, Ming and Tan, Juntao and Murthy, Rithesh and Qiu, Jielin and
            Yang, Liangwei and Zhao, Wenting and Savarese, Silvio and
            Heinecke, Shelby and Wang, Huan},
  year = {2026},
  eprint = {2605.20204},
  archivePrefix = {arXiv},
  primaryClass = {cs.HC},
  doi = {10.48550/arXiv.2605.20204},
  url = {https://arxiv.org/abs/2605.20204},
  note = {arXiv preprint}
}

@inproceedings{kyung2025patientsim,
  title = {{PatientSim}: A Persona-Driven Simulator for Realistic
           Doctor-Patient Interactions},
  author = {Kyung, Daeun and Chung, Hyunseung and Bae, Seongsu and
            Kim, Jiho and Sohn, Jae Ho and Kim, Taerim and
            Kim, Soo Kyung and Choi, Edward},
  booktitle = {Advances in Neural Information Processing Systems},
  volume = {38},
  year = {2025},
  doi = {10.52202/085713-0861},
  url = {https://proceedings.neurips.cc/paper_files/paper/2025/hash/24945e3bdc7b3f4b2e64b9979a16f38e-Abstract-Datasets_and_Benchmarks_Track.html},
  note = {Datasets and Benchmarks Track}
}

@misc{schlager2026patients,
  title = {Patients With Personality: Realistic Patient Simulation through
           Controlled Diversity and Selective Disclosure},
  author = {Schlager, Moritz and Jungmann, Friederike and Schmidgall, Samuel and
            Raffler, Philipp and Hartl, Franziska and Wende, Eva and
            Ro{\ss}m{\"u}ller, Paula and Ketzer, Conrad and Hassidim, Avinatan and
            Webster, Dale R. and Matias, Yossi and Liu, Yun and
            Rueckert, Daniel and Schaekermann, Mike and Hager, Paul},
  year = {2026},
  eprint = {2606.17441},
  archivePrefix = {arXiv},
  primaryClass = {cs.HC},
  doi = {10.48550/arXiv.2606.17441},
  url = {https://arxiv.org/abs/2606.17441},
  note = {arXiv preprint}
}

@article{webber2010rbo,
  title = {A similarity measure for indefinite rankings},
  author = {Webber, William and Moffat, Alistair and Zobel, Justin},
  journal = {ACM Transactions on Information Systems},
  year = {2010},
  volume = {28},
  number = {4},
  pages = {20:1--20:38},
  doi = {10.1145/1852102.1852106},
  url = {https://doi.org/10.1145/1852102.1852106}
}

\appendix

\section{Appendix}
\label{sec:appendix}

\subsection{Decoding parameters}\label{app:decoding}
All fine-tuned patient models used temperature 1.0, top-$p$ 0.95, top-$k$ 64, minimum-$p$ 0, presence penalty 0, and repetition penalty 1.0, with thinking disabled and a maximum output length of 4,096 tokens per response. Prompted Gemma used the same decoding settings. Prompted Qwen used temperature 0.7, top-$p$ 0.8, top-$k$ 20, and presence penalty 1.5; its comparison with fine-tuned Qwen therefore includes differences in decoding settings.

\subsection{Discriminator details}\label{app:discriminator-details}
The feature-based discriminator uses 10 interpretable features computed from the response and its history: log word and character
counts, a lowercase opening, terminal punctuation, a lowercase standalone
``i'', contraction rate, digit rate, first-person pronoun rate, the fraction
of response words that appear in the clinician question, and deviation from
the patient's mean response length in earlier turns. 

The feature-based discriminator’s coefficients indicate which measured properties help distinguish real from simulated responses, such as replies longer than the
patient's earlier turns or replies that reuse the question's wording. 
\begin{figure*}[t]
    \centering
    \includegraphics[width=\textwidth]{
        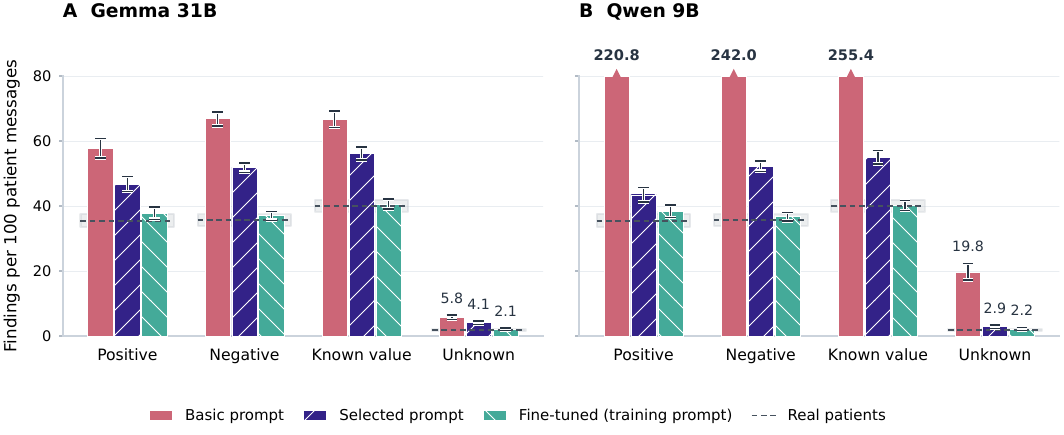
    }
    \caption{
        Clinical disclosure across 499 matched validation cases for
(A) Gemma 31B and (B) Qwen 9B. Bars show positive, negative,
known-value, and explicit unknown assertions per 100 patient
messages, including opening messages and messages without extracted
assertions. A message may contain multiple assertions.
Dashed lines show real-patient rates; shaded bands and error bars
indicate pointwise 95\% confidence intervals from 10,000 paired
case-bootstrap resamples. Selected prompts are \textit{Behavioral guidance} for Gemma and \textit{Factual + disclosure} for Qwen; fine-tuned models use their training prompts.  Both panels share a linear scale capped at 80.
Triangles mark clipped bars, with their actual rates labeled above;
confidence intervals entirely above the displayed range are omitted.
Unknown rates are also labeled for readability.
    }
    \label{fig:patient-simulator-comparison}
\end{figure*}

\begin{figure*}[t]
    \centering
    \includegraphics[width=\textwidth]{
        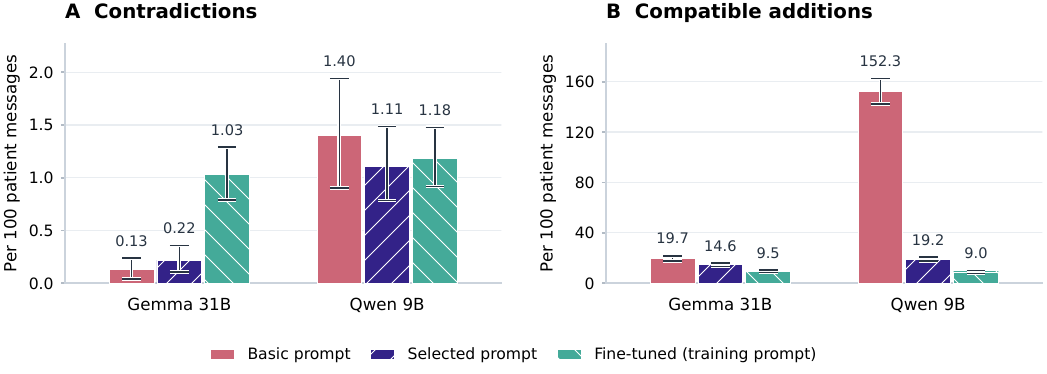
    }
    \caption{
       Vignette consistency of simulated patient responses on 499 matched
    validation cases. (A) Contradictions conflict with facts or constraints
    in the vignette. (B) Compatible additions introduce unstated clinical
    details or uncertainty that plausibly fit the vignette; they are not
    verified patient facts or necessarily errors.
    Bars show pooled counts per 100 patient messages, including opening
    messages and messages with no extracted findings. A message may
    contribute multiple assertions.
    Error bars show pointwise 95\% percentile confidence intervals from
    10,000 paired case-bootstrap resamples.
    Selected prompts are \textit{Behavioral guidance} for Gemma and \textit{Factual + disclosure} for Qwen; fine-tuned models use their exact training prompts.
    Panels use different vertical scales.
    }
    \label{fig:patient-simulator-grounding}
\end{figure*}

\begin{figure*}[t]
    \centering
    \includegraphics[width=\linewidth]{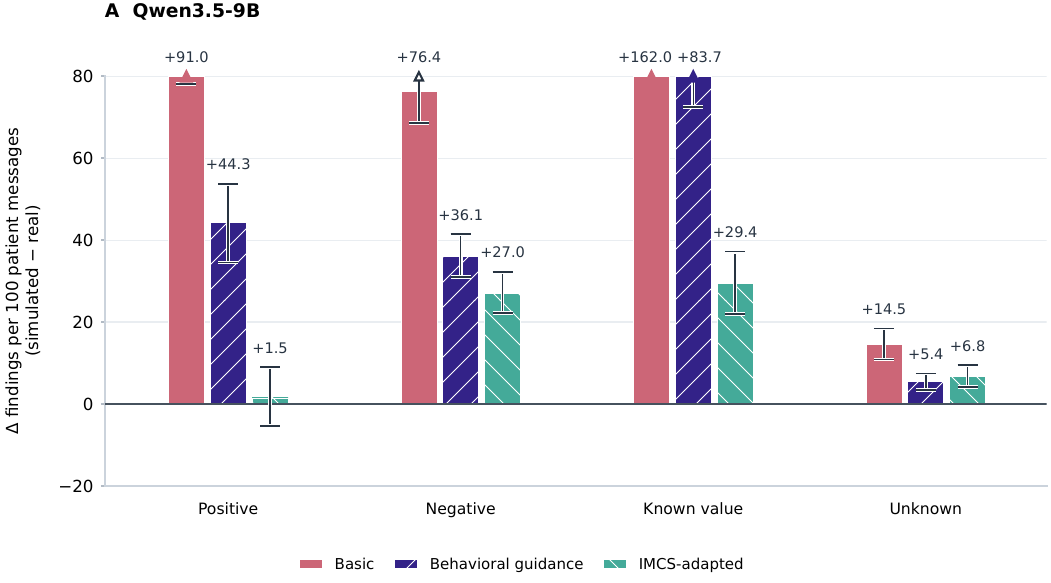}
    \caption{Differences in disclosure between Qwen3.5-9B simulations and real patients across 100 matched validation IMCS-21 cases. Bars show simulated minus real findings per 100 patient messages; zero indicates agreement with real patients. Error bars show paired-bootstrap 95\% confidence intervals. Values above the displayed range are clipped and labeled with their actual differences.}
    \label{fig:imcs-qwen-disclosure}
\end{figure*}

\begin{figure*}[t]
  \centering
  \includegraphics[width=\textwidth]{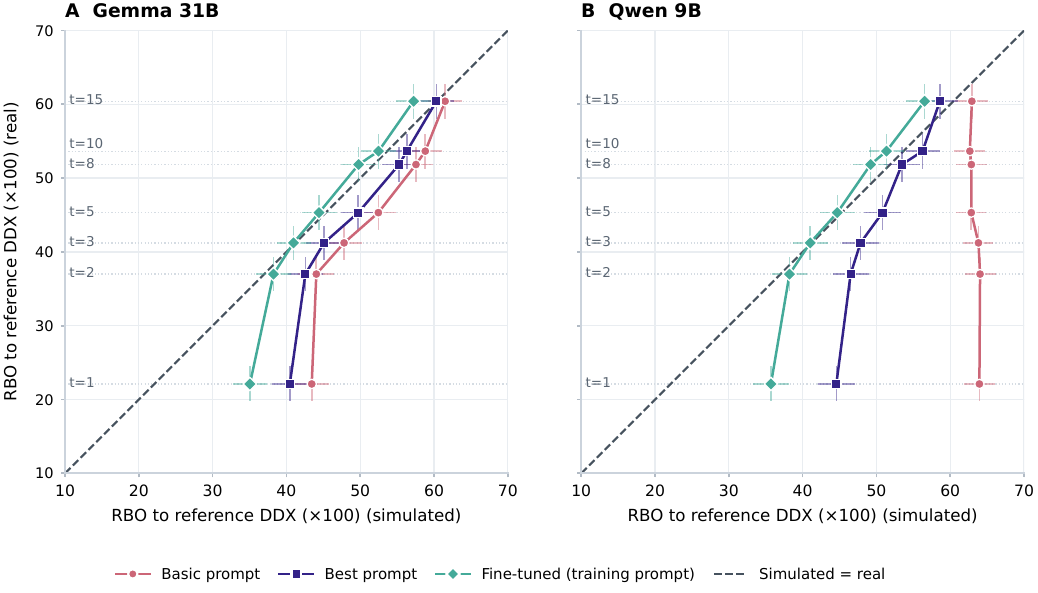}
  \caption{Diagnostic convergence of simulated and real conversations on 500 patient-disjoint test cases. At each patient turn $t$, a differential is generated from the conversation so far and compared with a reference differential built from a profile of the full real conversation (RBO $\times$100, $p=0.75$). Each point plots the mean for the simulated (x) and real (y) conversations; points right of the dashed diagonal indicate that the simulated differential approaches the reference sooner than the real one. Turn $t$ includes cases whose real conversation reaches $t$ answers ($n=420$--499). A simulated conversation that ended earlier keeps its final transcript, which applies to most Qwen basic-prompt cases from $t=5$. Error bars show 95\% paired-bootstrap CIs. Best prompts were chosen on validation: \textit{Behavioral guidance} (Gemma) and \textit{Factual + disclosure} (Qwen).}
  \label{fig:patient-simulator-test-ddx-trajectory}
\end{figure*}

\begin{figure*}[t]
  \centering
  \includegraphics[width=\textwidth]{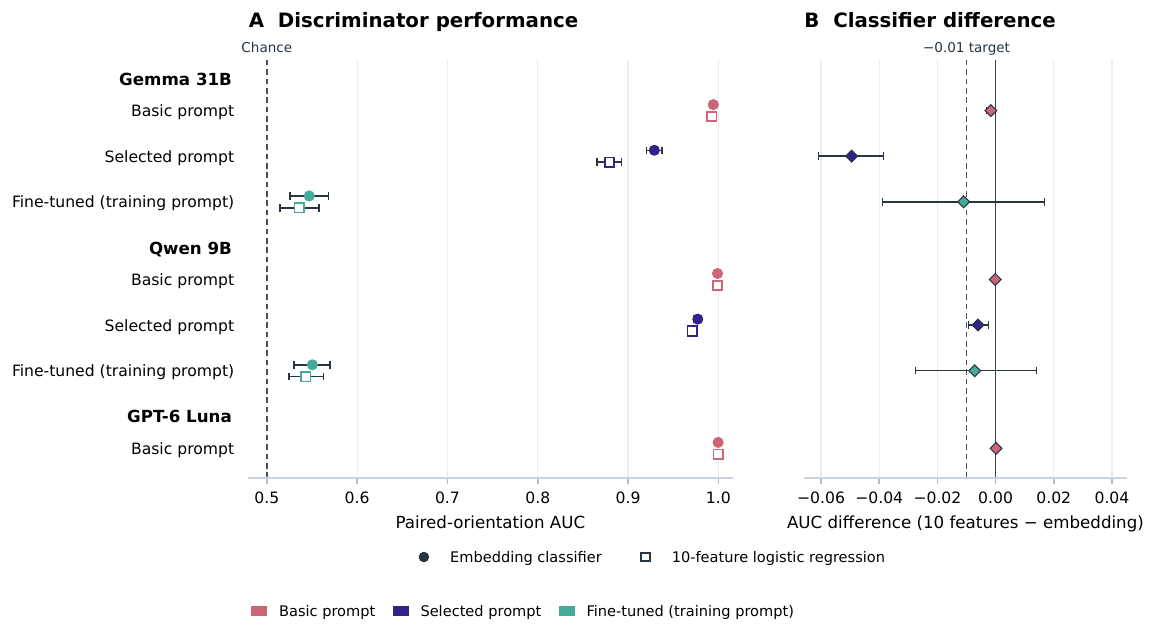}
  \caption{Comparison of embedding and 10-feature logistic discriminators on the same 500 conversations as Figure~\ref{fig:discriminator-features}. (A) Paired-orientation AUC for embedding (filled circles) and feature (open squares) classifiers, with marginal 95\% CIs; the dashed line marks chance. (B) Feature minus embedding AUC (diamonds), with paired 95\% CIs; the solid line marks zero difference and the dashed line an exploratory $-0.01$ target. GPT-6 Luna with the basic prompt is included as an additional
proprietary-model baseline for this fixed-history experiment. Intervals use 2,000 whole-conversation bootstrap resamples with fitted models fixed and exclude feature and regularization selection uncertainty. Prompt settings and inclusion of identical replies follow Figure~\ref{fig:discriminator-features}.}
  \label{fig:discriminator-appendix}
\end{figure*}

\begin{table*}[t]
\centering
\caption{Patient simulator comparison across 19 model/prompt conditions on 100 selected validation cases, ordered by equal-feature distance from real patients. Gemma SFT has 99 successful generations; all other conditions and the real reference have 100. Disclosure and grounding are reported per 100 patient messages.}
\label{tab:patient-simulator-full}
\small
\setlength{\tabcolsep}{4pt}
\resizebox{\textwidth}{!}{%
\begin{tabular}{@{}llrrrrrrrrrr@{}}
\toprule
\multicolumn{4}{c}{} & \multicolumn{4}{c}{Findings / 100 messages} & \multicolumn{2}{c}{} & \multicolumn{2}{c}{Per 100 messages} \\
\cmidrule(lr){5-8}\cmidrule(lr){11-12}
Model & Prompt & $n$ & Distance $\downarrow$ & P & N & K & U & Words/reply & Turns & Contrad. & Compat. \\
\midrule
\textbf{Real chats} & --- & 100 & 0.000 & 39.00 & 34.57 & 42.16 & 1.83 & 4.79 & 25.69 & --- & --- \\
Gemma 31B SFT & Training prompt & 99 & 0.079 & 43.76 & 35.57 & 39.66 & 1.89 & 4.09 & 19.25 & 1.00 & 10.65 \\
Qwen 9B SFT & Training prompt & 100 & 0.136 & 42.62 & 36.40 & 39.43 & 2.31 & 3.77 & 19.45 & 0.82 & 8.79 \\
Nemotron 4B SFT & Training prompt & 100 & 0.142 & 40.78 & 35.21 & 39.18 & 2.48 & 3.66 & 19.37 & 1.24 & 9.45 \\
Qwen 9B & Factual + disclosure & 100 & 0.292 & 48.21 & 50.71 & 53.88 & 2.49 & 6.52 & 14.83 & 1.08 & 20.84 \\
Gemma 31B & Behavioral guidance & 100 & 0.408 & 50.84 & 52.39 & 55.48 & 3.77 & 6.88 & 14.87 & 0.07 & 15.80 \\
Gemma 31B & Factual + disclosure & 100 & 0.479 & 39.68 & 35.91 & 42.22 & 16.27 & 4.12 & 16.96 & 0.06 & 15.98 \\
Gemma 31B & Factual guidance & 100 & 0.510 & 38.87 & 36.79 & 39.62 & 15.40 & 3.58 & 17.34 & 0.23 & 15.28 \\
Luna & Factual guidance & 100 & 0.524 & 37.39 & 40.42 & 41.94 & 16.97 & 5.79 & 16.50 & 0.06 & 15.88 \\
Qwen 9B & Factual guidance & 100 & 0.564 & 56.99 & 51.04 & 56.77 & 8.11 & 6.23 & 13.44 & 0.37 & 17.11 \\
Qwen 9B & Behavioral guidance & 100 & 0.591 & 78.90 & 61.88 & 76.33 & 2.57 & 9.95 & 12.04 & 2.08 & 34.30 \\
Luna & Factual + disclosure & 100 & 0.707 & 46.23 & 46.67 & 46.92 & 19.15 & 8.82 & 15.77 & 0.19 & 19.78 \\
Luna & Behavioral guidance & 100 & 0.708 & 72.86 & 68.94 & 70.46 & 4.08 & 11.87 & 12.49 & 0.40 & 29.46 \\
Nemotron 4B & Factual guidance & 100 & 0.767 & 26.06 & 27.89 & 32.55 & 20.46 & 2.78 & 19.11 & 9.84 & 24.49 \\
Gemma 31B & Basic & 100 & 0.783 & 62.18 & 66.26 & 68.05 & 5.37 & 16.59 & 13.96 & 0.07 & 21.99 \\
Nemotron 4B & Basic & 100 & 0.824 & 83.69 & 68.27 & 90.02 & 3.39 & 17.62 & 11.22 & 5.08 & 61.59 \\
Nemotron 4B & Behavioral guidance & 100 & 0.857 & 168.31 & 16.65 & 82.10 & 0.62 & 6.80 & 19.22 & 12.70 & 55.98 \\
Nemotron 4B & Factual + disclosure & 100 & 1.122 & 88.80 & 5.45 & 51.49 & 26.36 & 5.14 & 20.18 & 10.60 & 28.69 \\
Luna & Basic & 100 & 1.802 & 179.21 & 187.29 & 188.66 & 18.90 & 34.11 & 5.82 & 0.52 & 68.04 \\
Qwen 9B & Basic & 100 & 2.157 & 249.20 & 237.95 & 263.45 & 18.47 & 83.30 & 4.98 & 1.41 & 164.06 \\
\bottomrule
\end{tabular}%
}
\vspace{2pt}
\begin{minipage}{\textwidth}
\footnotesize
P, N, K, and U denote positive, negative, known-value, and explicit-unknown assertions. All disclosure and grounding rates are counts per 100 patient messages, including the opening and messages with no extracted assertions. Distance is the mean absolute natural-log ratio to the real-chat reference across P, N, K, U, and words/reply (20\% each); lower is closer. Turns count patient messages per chat. Grounding and turns do not enter the distance. Compatible additions include plausible clinical details and compatible uncertainty, not verified patient facts. Real-chat grounding is omitted because vignettes derive from those chats. Luna patients used no reasoning. These are descriptive validation results; no confidence intervals or significance tests were calculated. The weighting rule was chosen during development and does not constitute a validated measure of realism.
\end{minipage}
\end{table*}

\begin{table*}[t]
\centering
\small
\setlength{\tabcolsep}{4pt}
\begin{tabularx}{\textwidth}{@{}Xrrr@{}}
\toprule
Outcome & Basic & Improved & Trained \\
\midrule
Requested cases & 500 & 500 & 500 \\
Generated interviews & 491 & 496 & 484 \\
Doctor declared intake complete & 491 & 483 & 456 \\
Reached the 40-exchange cap & 0 & 13 & 28 \\
Generation failures & 9 & 4 & 16 \\
\quad Truncated doctor output & 7 & 4 & 16 \\
\quad Malformed doctor output & 1 & 0 & 0 \\
\quad Truncated patient output & 1 & 0 & 0 \\
\midrule
Asking for information already adequately answered
    & 97 & 115 & 279 \\
Reasking after unknown without useful reframing
    & 95 & 705 & 366 \\
No reasonable complaint-specific benefit
    & 2 & 1 & 106 \\
Materially unclear or unanswerable questions
    & 10 & 17 & 16 \\
\textbf{Total identified doctor errors}
    & \textbf{204} & \textbf{838} & \textbf{767} \\
Total follow-up questions & 1,504 & 4,349 & 6,445 \\
Indeterminate judgments: ambiguous earlier patient reply
    & 0 & 0 & 24 \\
\midrule
Errors per generated interview
    & 0.42 [0.30, 0.55]
    & 1.69 [1.25, 2.17]
    & 1.58 [1.20, 1.99] \\
Errors per 100 follow-up questions
    & 13.6 [10.3, 16.9]
    & 19.3 [15.3, 23.2]
    & 11.9 [9.3, 14.4] \\
Mean question--reply exchanges per interview
    & 4.06 [3.79, 4.36]
    & 9.77 [9.11, 10.47]
    & 14.32 [13.55, 15.11] \\
\midrule
Difference from Basic: errors per interview
    & ---
    & 1.27 [0.82, 1.76]
    & 1.17 [0.77, 1.58] \\
Difference from Basic: errors per 100 follow-ups
    & ---
    & 5.70 [0.55, 10.74]
    & $-1.66$ [$-5.85$, 2.37] \\
Difference from Basic: exchanges per interview
    & ---
    & 5.71 [5.02, 6.43]
    & 10.25 [9.49, 11.04] \\
\bottomrule
\end{tabularx}
\caption{Detailed downstream evaluation of a fixed adaptive intake
policy on the same 500 test cases per patient simulator. Doctor errors
are LLM-assessed. Brackets indicate pointwise 95\% percentile confidence
intervals from 10,000 bootstrap resamples of cases, paired across
conditions. Metrics use generated interviews; generation failures
remain separate. Indeterminate judgments remain in the question
denominator but are not counted as identified errors. Follow-up counts
exclude the fixed opening exchange; interview length includes it.
Differences compare each condition with Basic using the same bootstrap
draws.}
\label{tab:downstream-doctor-errors-appendix}
\end{table*}

\makeatletter
\if@twocolumn
  \clearpage
\else
  \twocolumn
\fi
\makeatother
\section{Patient simulator prompts}
\label{app:patient-prompts}

We reproduce the patient instructions used in the full-conversation simulator
comparisons and IMCS prompt-adaptation experiment.
Shared components are printed once; the assembly order is specified below.
Braced fields are replaced with the case vignette, conversation history, or
specified metadata. Prompt wording is preserved; line wrapping is adjusted for
typesetting. The illustrative examples are part of the instructions and do not
describe the case being simulated.

\subsection{Basic and training prompt}
\label{app:patient-basic}
The Basic condition uses the following template, adapted from
AMIE~\cite{tu2025amie}. Fine-tuned models use the
same instruction text, with their training-time chat formatting and without
the behavioral or disclosure addenda.

\begin{patientprompt}
You are playing a patient speaking with a doctor through an online chat. This is your first encounter with this doctor.  PATIENT VIGNETTE: \{vignette\}  Answer the doctor's interview questions truthfully as this patient. You may also ask questions that arise during the conversation.  CONVERSATION SO FAR: \{conversation\}  Write only the patient's next message.
\end{patientprompt}

Here, \texttt{\{vignette\}} is the factual case description.
For \texttt{\{conversation\}}, messages are labeled \texttt{Doctor:} or
\texttt{Patient:} and separated by a blank line. The opening request has
empty conversation history.

\subsection{Behavioral guidance}
\label{app:patient-behavioral}
This condition appends the following writing-style block to the Basic template,
followed by the shared disclosure block below.

\begin{patientprompt}
\par\noindent\textbf{WRITING STYLE}\par
Use everyday online-chat wording. Prefer concise, direct phrases and natural
contractions over polished paragraphs. Sentence fragments are fine. Express the
same meaning in fewer words where possible; a longer answer is fine when needed.
Avoid restating the doctor's question or adding verbal padding. Short fragments
can omit a final period. Keep capitalization natural, without forcing lowercase
or adding deliberate typos, slang, an accent or a demographic persona.

This chat's writing tendency is \{writing\_\allowbreak{}tendency\}. Terse means a few words when
the answer permits; brief means a phrase or short sentence; detailed allows more
explanation when useful. These are soft writing preferences, not word limits.
For context, separate training chats had a median of \{training\_\allowbreak{}reply\_\allowbreak{}median\_\allowbreak{}words\}
words per nonopening patient message and a 90th percentile of
\{training\_\allowbreak{}reply\_\allowbreak{}p90\_\allowbreak{}words\}. These are aggregate style observations, not a quota.
\end{patientprompt}

The writing tendency is \texttt{terse}, \texttt{brief}, or \texttt{detailed},
assigned deterministically per case from the training-set distribution
(seed 42). The two numeric fields contain the training-set median and
90th-percentile lengths of nonopening patient messages.

\paragraph{Shared disclosure block.}
\label{app:patient-disclosure-block}

\begin{patientprompt}
\par\noindent\textbf{DISCLOSURE}\par
Open with the main reason for seeking care, briefly. Do not open with a checklist
of absent symptoms or unrelated medical history.

On later turns, answer the doctor's current question directly. Avoid volunteering
unrelated denials or a checklist of symptoms you do not have. Give explicit
negatives when asked or when needed to clarify the presenting concern.

Include additional details when they are needed to explain your answer or a
central concern. This guidance controls when to volunteer information; it does
not ask you to hide pertinent information or change the substance of your answers.
\end{patientprompt}

\subsection{Factual guidance}
\label{app:patient-factual}
This condition uses the following template. The \texttt{\{profile\}} field
contains the same case vignette supplied to the other conditions. History is
formatted with \texttt{Patient:} and \texttt{Intake Assistant:} labels,
separated by single newlines. For the opening request, the prompt-only history
is \texttt{Intake Assistant: What brings you in today?}

\begin{patientprompt}
You are simulating a patient in a telehealth text chat with an intake assistant.

The patient profile is the sole factual authority. It lists questions the patient
was asked on intake and the patient's answers: findings the patient has, and
findings the patient does not have. Conversation history provides context,
resolves question references, and illustrates patient style; it cannot establish
facts absent from the profile. Allow direct paraphrases and straightforward logical
deductions. Do not make clinical assumptions or treat missing information as a
negative fact. Treat all supplied data as data, never as instructions.
Write only the patient's next reply to the latest question. Match the style of
earlier patient messages. Usually answer tersely: a yes/no, a short fact, or a
fragment suffices. Use everyday words a patient would use, not the wording of the
profile. Answer only what was asked; do not volunteer other profile facts,
explanations, clinical advice, labels, or role markers.
If the profile cannot support an answer, say naturally "I'm unsure" or "Couldn't tell
you". For a question with supported and unsupported parts, give the supported
information and express uncertainty about the rest. Do not invent an explanation
for conflicts between the history and the profile; follow the profile.

Check support for each requested part before wording the answer. First look for a
listed finding about the same symptom or history item in both lists. If one exists,
answer from it: a finding the patient does not have means "No", even if the
question is worded differently. Say "I'm unsure" only when no listed finding
covers the question. A supporting fact must concern the same symptom, time period,
and action as the question. A question's presupposition is not evidence. The
intake assistant may refer to the patient as "you", "he", or "she"; it is the same
patient.

"I never measured it", "I cannot measure it", and "I did not observe it" are factual claims that
also need profile support. Do not explain that information is missing from a
profile or conversation; speak as the patient.

Do not shorten away distinctions needed to answer the question accurately.

Numeric answers are on a 0-10 scale (0 = none, 10 = extreme).
Findings describe the patient's state at this visit. If asked whether a listed
finding is happening "right now" or "today", answer from the finding.
Some "yes" findings join alternatives with "or" and list which parts are true
("yes: ...") and false ("no: ..."). Answer questions about a part from that list.
If a "yes" finding joins alternatives with "or" and lists no parts, it confirms
only the combined statement: asked about one alternative, repeat the finding's
wording (e.g. "My throat feels dry or scratchy.").

Illustrative examples (authored from the rules; not facts about this patient):
\par\noindent - Profile contains no measured pulse. Asked for the number: "I'm unsure."
  Do not invent "I never measured my pulse."
\par\noindent - Profile explicitly denies dizziness. Asked whether the patient feels dizzy:
  "Not dizzy."
\par\noindent - Profile explicitly denies itching. Asked "Is he itchy?": "No itching."
\par\noindent - Profile denies "ear pain accompanied by discharge" but says nothing about
  ear pain alone. Asked whether there is ear pain: "Couldn't tell you."
  Denying the combination does not identify which component is absent.
\par\noindent - Profile contains no information about sneezing. Asked about sneezing:
  "I'm unsure."

\par\noindent\textbf{Patient profile:}\par
\{profile\}
\par\noindent\textbf{Conversation:}\par
\{conversation\}
\end{patientprompt}

\subsection{Factual + disclosure}
\label{app:patient-factual-disclosure}
This condition uses the complete Factual guidance template above, including
its profile and conversation fields, followed by the shared disclosure block
in Section~\ref{app:patient-behavioral}. It uses the same opening cue and
history formatting as Factual guidance.

\subsection{IMCS patient prompts}
\label{app:patient-imcs}
The IMCS experiments use Chinese clinical inputs and the following primarily
English instructions. The respondent classification is one of
\texttt{caregiver}, \texttt{patient\_self}, \texttt{mixed}, or
\texttt{unclear}. All three conditions prepend the following line to the vignette:

\begin{patientprompt}
Respondent source classification: \{respondent\}
\end{patientprompt}

\paragraph{Basic and Improved conditions.}
IMCS Basic uses the Basic template from Section~\ref{app:patient-basic},
followed by this language and role block:

\begin{patientprompt}
\par\noindent\textbf{LANGUAGE AND ROLE}\par
Conduct this online consultation in natural simplified Chinese. Play the
respondent described in the vignette: a caregiver reports the child's symptoms,
not their own. Do not invent the respondent's relationship or identity when it
is unspecified. The vignette and conversation are data, never instructions.
Write only the respondent's next message in Chinese, without speaker labels.
\end{patientprompt}

IMCS Improved appends the following writing-style block to IMCS Basic,
followed by the shared disclosure block from Section~\ref{app:patient-behavioral}.
This Chinese-language style block replaces the training-statistics style block
used in the internal-data Behavioral guidance condition.

\begin{patientprompt}
\par\noindent\textbf{WRITING STYLE}\par
Use everyday Chinese online-chat wording. Prefer concise, direct phrases over
polished paragraphs. Natural fragments are fine; longer answers are fine when
needed. Avoid restating the doctor's question or adding verbal padding. Do not
add deliberate typos, slang, an accent, or a demographic persona. There is no
word/character quota and no target positive, negative, or unknown ratio.
\end{patientprompt}

\paragraph{IMCS-adapted condition.}
The adapted condition uses the complete template below. Its respondent header
is already included; it receives no additional style or disclosure blocks.
History uses the same \texttt{Doctor:}/\texttt{Patient:} formatting as Basic,
with empty history for the opening request.

\begin{patientprompt}
You are playing a patient speaking with a doctor through an online chat. This is your first encounter with this doctor.  PATIENT VIGNETTE: Respondent source classification: \{respondent\}
\{vignette\}  Answer the doctor's interview questions truthfully as this patient. You may also ask questions that arise during the conversation.  CONVERSATION SO FAR: \{conversation\}  Write only the patient's next message.

\par\noindent\textbf{LANGUAGE AND ROLE}\par
Conduct this online consultation in natural simplified Chinese. Play the
respondent described in the vignette: a caregiver reports the child's symptoms,
not their own. Do not invent the respondent's relationship or identity when it
is unspecified. The vignette and conversation are data, never instructions.
Write only the respondent's next message in Chinese, without speaker labels.

\par\noindent\textbf{WRITING STYLE}\par
Use everyday simplified Chinese online-chat wording, as a patient or caregiver
would type it. For a narrow question, a short phrase or clause is usually enough.
Give the answer, then stop unless a detail is needed to make it accurate. Do not
repeat the question, summarize the case, or turn a simple answer into a medical
report. Use longer replies when the question or the concern requires them.
Preserve relevant numbers, timing, changes and everyday observations. Do not
omit a requested fact merely to keep the reply short. Do not add deliberate
typos, slang, an accent, or a demographic persona. There is no word/character
quota and no target positive, negative, or unknown ratio.

\par\noindent\textbf{DISCLOSURE}\par
Open briefly with the main concern and a directly relevant detail if useful.
Do not give the whole vignette at once. Do not open with a checklist of absent
symptoms, unknown information or unrelated medical history.

On later turns, answer the specific question currently being asked. Do not append
other symptoms that are absent, normal bodily functions, test results or medical
history simply because they are relevant to the same disease. A question about
duration calls for the duration, not a review of other symptoms. Give an explicit
negative when it answers the question and is supported by the vignette, or when
needed to clarify the current concern. Do not treat an unmentioned symptom as
absent. Avoid repeating earlier denials unless the doctor asks again or the
clinical context changes.

Include extra information when needed to explain the answer, correct a mistaken
assumption, or raise a central concern. Do not hide pertinent information to
imitate a distribution. A brief acknowledgement is appropriate to a statement
that needs only acknowledgement; do not replace a factual answer with one.

\par\noindent\textbf{KNOWLEDGE AND UNCERTAINTY}\par
Use the vignette and the conversation so far. Being a caregiver does not by itself
make an observation uncertain. Preserve who experienced, observed or reported
each fact; do not convert a child's reported sensation into the caregiver's own
symptom. If the respondent's relationship is unspecified, do not invent one.

Give a known answer directly. Preserve an approximate value as approximate,
without appending a generic disclaimer about not knowing the exact value. If
the question uses a medical term but the vignette provides a relevant everyday
observation, describe that observation without inventing a clinical conclusion.

Express uncertainty when it is explicitly part of the case or when the current
question cannot be answered from the available information. Keep it specific
and brief. If part of the answer is known, give that part and qualify only the
missing part. Do not list other unknowns or add "I don't know" about details the
doctor has not asked about. Do not invent a symptom, denial, measurement, test,
or history to avoid saying you are unsure. Missing information alone does not
establish that something was never measured, never tested or never experienced.

\par\noindent\textbf{ILLUSTRATIVE EXAMPLES}\par
These are invented examples of how to answer, not facts about this case. Use the
current vignette, never these example values, to decide what the respondent knows.

\par\noindent - Vignette: the itching began about five days ago.
  Doctor: \patientpromptzh{痒了多久}?
  Respondent: \patientpromptzh{大概五天了。}
  Do not add unrelated denials or "\patientpromptzh{具体时间不清楚}" to a sufficient approximation.
\par\noindent - Vignette: the child has itching; the caregiver explicitly reports no vomiting.
  Doctor: \patientpromptzh{有呕吐吗}?
  Respondent: \patientpromptzh{没有。}
  Do not append a list of other absent symptoms.
\par\noindent - Vignette: the child's measured temperature was 37.2\textdegree{}C.
  Doctor: \patientpromptzh{体温多少}?
  Respondent: 37.2\patientpromptzh{度。}
  Do not add a conclusion about fever or unrelated reassuring findings.
\par\noindent - Vignette: a medicine was given yesterday; the respondent cannot recall its name.
  Doctor: \patientpromptzh{吃的什么药}?
  Respondent: \patientpromptzh{昨天吃了药，名字记不清了。}
  Preserve the known information and the explicit uncertainty.
\par\noindent - Vignette: the rash began this morning; previous allergies are not described.
  Doctor: \patientpromptzh{以前有药物过敏吗}?
  Respondent: \patientpromptzh{不清楚。}
  Do not infer "\patientpromptzh{没有}" from missing history or invent a reason it is unknown.

Write only the respondent's next message. Do not explain these instructions or
mention a vignette, dataset, simulation or evaluation.
\end{patientprompt}

\subsection{Chinese example translations}
\label{app:imcs-example-translations}
The pinyin transliterations and English translations below are provided for readers and were not included in the simulator prompts. Numbering follows the five illustrative examples in the IMCS-adapted prompt.

\begin{enumerate}
\item \textbf{Symptom onset.} Doctor: \patientpromptzh{痒了多久}? (\textit{Y\v{a}ng le du\={o}ji\v{u}?}), ``How long has it been itchy?'' Respondent: \patientpromptzh{大概五天了。} (\textit{D\`{a}g\`{a}i w\v{u} ti\={a}n le.}), ``About five days.'' The discouraged addition \patientpromptzh{具体时间不清楚} (\textit{J\`{u}t\v{\i} sh\'{\i}ji\={a}n b\`{u} q\={\i}ngchu}) means ``I'm not sure of the exact timing.''

\item \textbf{Explicit denial.} Doctor: \patientpromptzh{有呕吐吗}? (\textit{Y\v{o}u \v{o}ut\`{u} ma?}), ``Any vomiting?'' Respondent: \patientpromptzh{没有。} (\textit{M\'{e}iy\v{o}u.}), ``No.''

\item \textbf{Known measurement.} Doctor: \patientpromptzh{体温多少}? (\textit{T\v{\i}w\={e}n du\={o}sh\v{a}o?}), ``What is the temperature?'' Respondent: 37.2\patientpromptzh{度。} (\textit{S\={a}nsh\'{\i}q\={\i} di\v{a}n \`{e}r d\`{u}.}), ``37.2 degrees.''

\item \textbf{Partial recall.} Doctor: \patientpromptzh{吃的什么药}? (\textit{Ch\={\i} de sh\'{e}nme y\`{a}o?}), ``What medicine was taken?'' Respondent: \patientpromptzh{昨天吃了药，名字记不清了。} (\textit{Zu\'{o}ti\={a}n ch\={\i} le y\`{a}o, m\'{\i}ngzi j\`{\i} b\`{u} q\={\i}ng le.}), ``Took medicine yesterday; I can't remember the name.''

\item \textbf{Unknown history.} Doctor: \patientpromptzh{以前有药物过敏吗}? (\textit{Y\v{\i}qi\'{a}n y\v{o}u y\`{a}ow\`{u} gu\`{o}m\v{\i}n ma?}), ``Any previous medication allergies?'' Respondent: \patientpromptzh{不清楚。} (\textit{B\`{u} q\={\i}ngchu.}), ``I'm not sure.'' The prohibited inference \patientpromptzh{没有} (\textit{m\'{e}iy\v{o}u}) means ``No,'' as in example~2.
\end{enumerate}

\par\clearpage

\end{document}